\documentclass[10pt,twocolumn,letterpaper]{article}

\usepackage[pagenumbers]{cvpr}

\usepackage{multirow}

\providecommand{\cmark}{\ensuremath{\checkmark}}
\providecommand{\xmark}{\ensuremath{\times}}

\definecolor{cvprblue}{rgb}{0.21,0.49,0.74}
\usepackage[breaklinks,colorlinks,allcolors=cvprblue]{hyperref}

\title{LongTermSeg3D: Online Zero-Shot 3D Instance Segmentation with Long-Term Map Updating}

\author{
Xinyang Zhu \quad Bo Feng \quad Li Yao \quad Yuanyang Zhang\\
School of Computer Science and Engineering, Southeast University, Nanjing, China
}

\hypersetup{pdftitle={LongTermSeg3D: Online Zero-Shot 3D Instance Segmentation with Long-Term Map Updating},
  pdfauthor={Xinyang Zhu, Bo Feng, Li Yao, Yuanyang Zhang}}

\begin{document}
\maketitle
\begin{abstract}
Online zero-shot 3D instance segmentation is a challenging task for embodied applications. Existing methods have achieved promising results by leveraging the rich 2D segmentation priors provided by visual foundation models (VFMs). However, these methods generally assume that the scene remains unchanged. In long-term observations, this assumption may no longer hold, as objects can move or disappear, leaving outdated instances and geometry in the reconstructed map. Detecting such changes is challenging due to occlusions, incomplete observations, and continuously updated instance identities. To address these challenges, we propose an online framework that combines open-vocabulary 3D instance segmentation with long-term scene updating. Our framework maintains instance submaps over a shared global map and integrates disjoint merging with multi-observation change verification. It tracks submaps through updates and merges to identify and remove outdated instances and geometry while maintaining consistent 3D segmentation results. Extensive experiments on ScanNet200 and SceneNN demonstrate that our method also improves instance segmentation performance in static scenes. Evaluations on 3RScan and Flat further show its effectiveness in long-term scene updating.
\end{abstract}
\section{Introduction}
\label{sec:intro}

Online 3D instance segmentation aims to identify and segment object instances while incrementally reconstructing a 3D scene. Recent methods use visual foundation models to generate 2D instance masks and combine them across views, enabling 3D instance segmentation without training on a fixed set of 3D categories~\cite{yin2024sai3d,tang2025onlineanyseg}. These methods can be broadly divided into offline and online approaches. Offline methods aggregate observations from multiple views to obtain consistent 3D instances~\cite{yin2024sai3d,nguyen2024open3dis,yan2024maskclustering}. Online methods process incoming frames sequentially and associate new masks with existing instances as the scene is reconstructed~\cite{tang2025onlineanyseg,xu2025embodiedsam}. The latter are useful for robots that need to understand a scene while exploring it.

\begin{figure}[t]
    \centering
    \includegraphics[width=\linewidth]{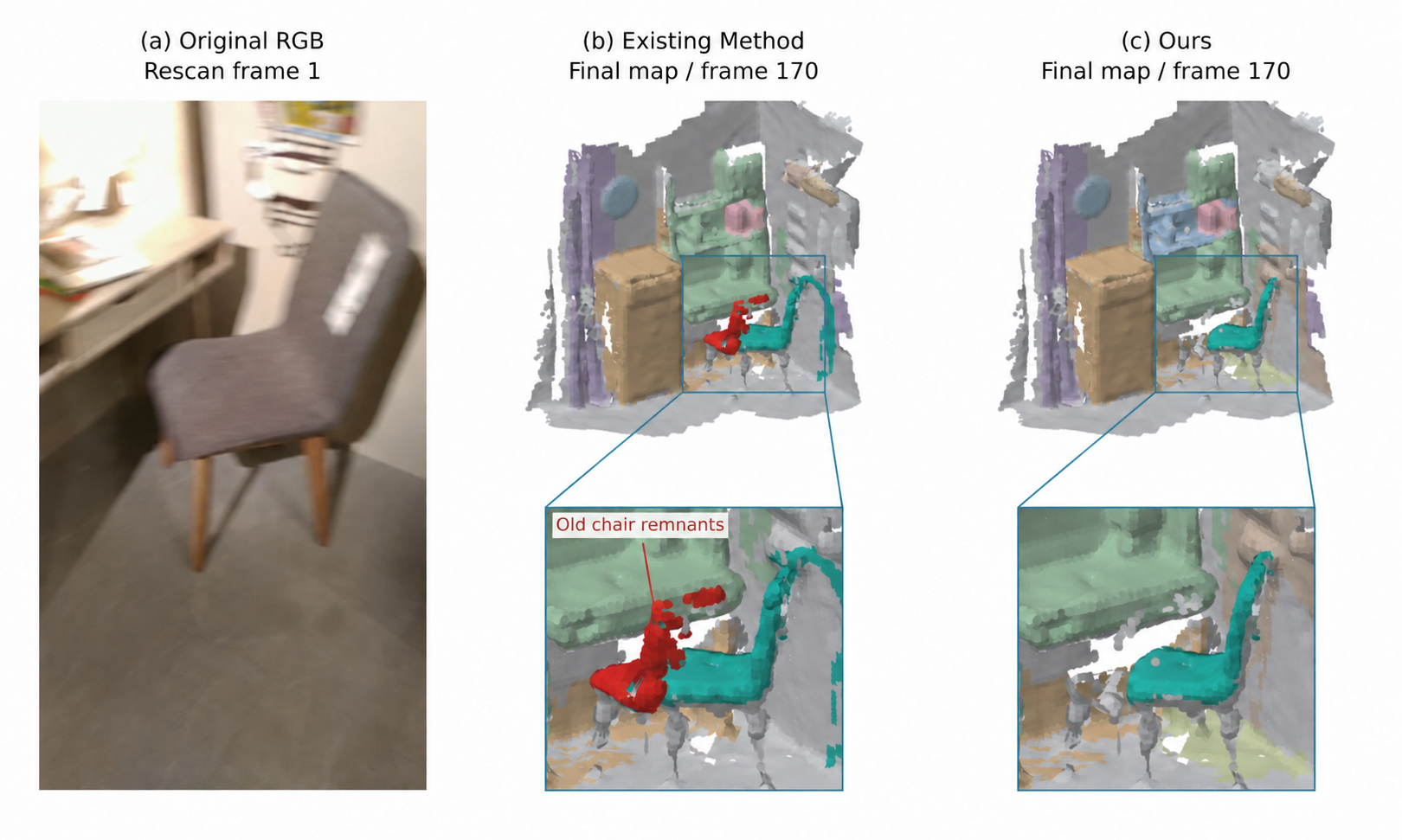}
    \caption{\textbf{Motivation for long-term scene updating.} (a) An RGB frame from a later scan shows the current scene. (b) Existing method accumulates observations without explicitly handling scene changes, leaving remnants of a previous chair in the final reconstructed map. (c) Our method removes the outdated geometry while preserving the current scene. The enlarged regions highlight the difference in the chair area.}
    \label{fig:motivation}
\end{figure}

However, these approaches generally treat the scene as static, overlooking the long-term environmental changes that occur during robot operation. Objects may be moved, removed, or replaced between visits~\cite{qian2022pocd,schmid2024khronos}. Under this static assumption, these methods mainly accumulate observations for scene reconstruction and instance segmentation, without explicitly checking whether previously mapped objects are still present. In changing environments, this can leave outdated instances and geometry alongside newly reconstructed objects. Fig.~\ref{fig:motivation} shows a typical example. After a chair has moved, an online segmentation method reconstructs it at its new position but still retains parts of its old geometry in the map. Reliable long-term map updating requires distinguishing actual scene changes from apparent changes caused by occlusion or incomplete observations. It also requires maintaining consistent instance associations throughout change verification, despite identity changes caused by online merging.

To address these challenges, we propose an online framework that integrates open-vocabulary 3D instance segmentation with long-term scene updating. We maintain instance submaps over a shared global truncated signed distance function (TSDF) map~\cite{curless1996volumetric}. Each submap records an instance's associated voxels, features, and past observations. This representation links each instance to the geometry that needs to be updated when a change is confirmed. As observations accumulate, the same object may be represented by multiple submaps that need to be merged. We therefore introduce a disjoint merging strategy to reduce the risk of merging different objects through a chain of incorrect associations.

For long-term scene changes, we introduce an RGB-D verification process. When depth or color contradictions indicate a potential change, we activate the corresponding instance for further verification. Normal mapping and instance merging continue, while saved observation records allow us to track the instance as it is updated or merged. Subsequent observations are compared against the latest state of the tracked instance to accumulate evidence and determine whether the change should be confirmed.

After a change is confirmed, we remove the corresponding current instance instead of deleting only the points where contradictions were observed. Local removal may leave other outdated parts of the object in the map. To protect nearby valid instances, we clear only the TSDF voxels used exclusively by the removed instance and retain voxels shared with other submaps. At map export, we further apply Observation-Based Segmentation Refinement (\emph{ObsRefine}), which uses depth maps and 2D masks from previous frames to refine 3D instance labels and improve segmentation quality without changing the reconstructed geometry.

Our main contributions are summarized as follows:
\begin{itemize}
    \item We introduce an instance-submap representation over a shared global TSDF for instance tracking and retirement, and a disjoint merging strategy to reduce erroneous chain merging.

    \item We propose multi-observation RGB-D verification to identify outdated instances during online mapping. Confirmed instances are retired by removing exclusively owned geometry while preserving geometry shared with other valid instances.

    \item Extensive experiments on ScanNet200 and SceneNN demonstrate improved online 3D instance segmentation. Evaluations on 3RScan and Flat further demonstrate effective long-term scene updating, supported by our proposed deletion quality metrics and detailed ablation studies.
\end{itemize}
\section{Related Work}
\label{sec:related_work}

\noindent\textbf{VFM for 3D Segmentation.}
Vision foundation models (VFMs) trained on large-scale image and video data generalize well across 2D segmentation tasks \cite{kirillov2023sam,ravi2025sam2,li2023semanticsam,zhang2023openseed,zou2023seem,qi2023cropformer}. Extending this success to 3D remains challenging due to limited annotated 3D data, motivating recent work to draw on the rich priors of pretrained 2D VFMs~\cite{radford2021clip} for 3D segmentation \cite{yin2024sai3d,yan2024maskclustering,peng2023openscene,jatavallabhula2023conceptfusion,huang2024openins3d}. Offline approaches typically establish 2D to 3D correspondences and aggregate mask evidence into consistent 3D instances~\cite{lu2023ovir,takmaz2023openmask3d,yang2023sam3d,xu2025sampro3d}. For example, SAI3D \cite{yin2024sai3d} and Open3DIS \cite{nguyen2024open3dis} use 2D masks to guide 3D region grouping, while MaskClustering \cite{yan2024maskclustering} resolves cross-view associations through view-consensus-based graph clustering. SAM2Object \cite{zhao2025sam2object} further improves cross-view consistency with SAM 2 tracking and consolidates the resulting masks for 3D clustering.

The rapid development of embodied AI and robotics has driven a growing demand for online 3D segmentation~\cite{liu2022ins,xu2025embodiedsam,du2026moonseg3r,huang2021supervoxel,zhang2020fusionaware}. In this online setting, RGB-D frames are processed sequentially, with incomplete scene geometry and no access to future views \cite{xu2025embodiedsam,tang2025onlineanyseg,deng2026ovi,zhai2026onlinepg,weder2025alster}. These constraints limit the direct use of offline aggregation and motivate efficient incremental fusion of 2D predictions~\cite{narita2019panopticfusion,grinvald2019volumetric,tie20242,gu2024conceptgraphs,deng2025openvox,mccormac2017semanticfusion,mccormac2018fusionpp,runz2018maskfusion}. Open-Fusion \cite{yamazaki2024open} integrates region-level vision-language features into volumetric maps, while EmbodiedSAM \cite{xu2025embodiedsam} learns to associate SAM-guided 3D instances across frames. OnlineAnySeg \cite{tang2025onlineanyseg} uses voxel hashing to maintain spatial associations between masks and combines them with feature similarity for zero-shot online merging, enabling efficient segmentation as the scene is reconstructed.

\noindent\textbf{Long-term Scene Updating in 3D Reconstruction.}
Objects may move, appear, or disappear between scans, leaving outdated instances and geometry in the reconstructed scene. Existing VFM-guided online zero-shot segmentation methods mainly focus on instance association, with limited attention to long-term scene changes~\cite{tang2025onlineanyseg}. In 3D reconstruction, however, a range of methods have addressed such changes through scene differencing, probabilistic object updates, and object-level map maintenance~\cite{ambrus2014metarooms,fehr2017tsdf,qian2022pocd,schmid2022panoptic,schmid2024khronos}. For example, Panoptic Multi-TSDFs~\cite{schmid2022panoptic} represents reconstructed objects as separate submaps, enabling outdated object geometry to be removed as a whole.

Recent work has explored 3D scene change detection and map updating using 3D Gaussian representations~\cite{lu2025_3dgscd,yugay2026gaussian}. For example, Gaussian Mapping for Evolving Scenes (GaME)~\cite{yugay2026gaussian} leverages high-quality RGB renderings from 3D Gaussian Splatting~\cite{kerbl2023gaussians} to detect appearance inconsistencies between the reconstructed scene and new observations. In our TSDF-based setting, rendered colors and depths are less reliable. We therefore introduce a dedicated detection and verification mechanism to distinguish actual scene changes from reconstruction errors. Our framework integrates online zero-shot 3D instance segmentation with long-term map updating, enabling the detection of outdated instances and the removal of their geometry.

\begin{figure*}[t]
    \centering
    \includegraphics[width=\textwidth]{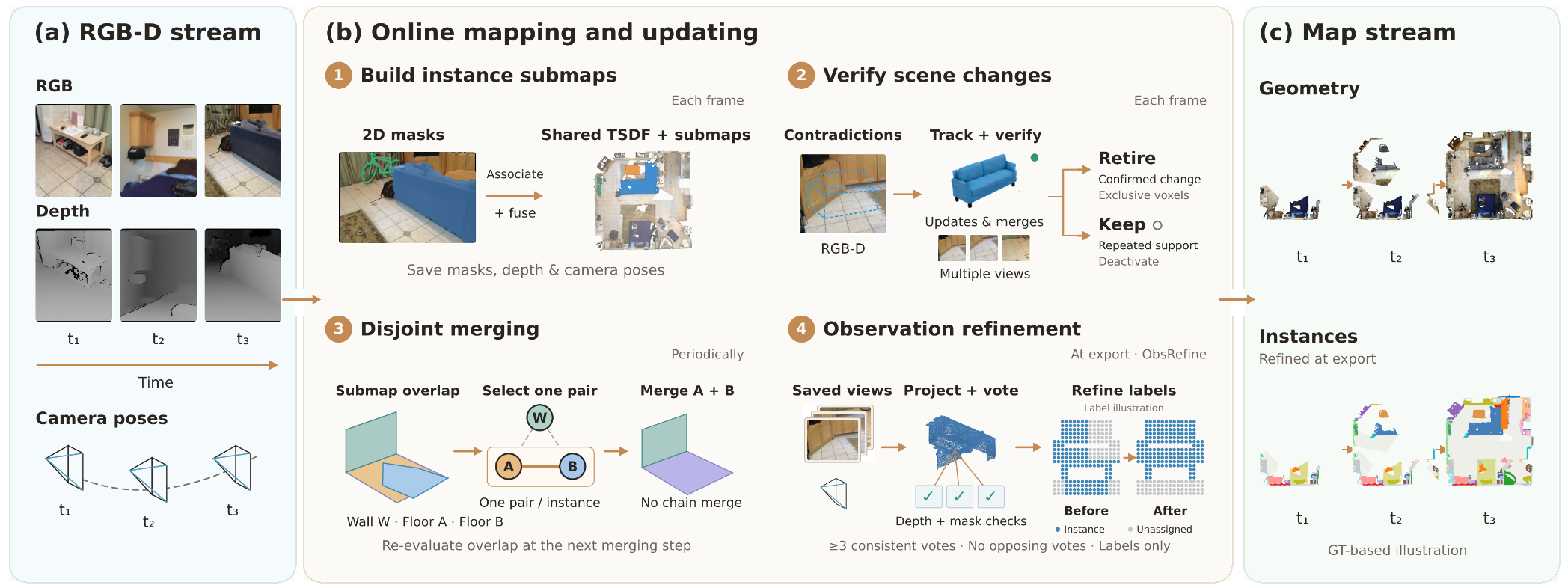}
    \caption{\textbf{Overview of our framework.} (a) The input consists of an RGB-D sequence and camera poses. (b) We back-project 2D instance masks into 3D and construct instance submaps over a shared global TSDF. Depth and color contradictions activate candidate instances, which are tracked through updates and merges. Subsequent observations are evaluated against their latest states. Confirmed changes lead to instance retirement and removal of exclusively associated voxels, while repeated supporting observations deactivate the candidates. In parallel, periodic disjoint merging consolidates submaps, with each instance participating in at most one pair per merging step. Then, ObsRefine refines labels at export. (c) The framework produces an updated scene reconstruction and its 3D instance segmentation.}
    \label{fig:pipeline}
\end{figure*}

\section{Method}
\label{sec:method}

Given a sequence of RGB images, depth maps, camera poses, and camera intrinsics, our goal is to reconstruct a scene and perform open-vocabulary 3D instance segmentation online while detecting long-term scene changes and updating the map accordingly. The output is an up-to-date reconstructed point cloud $S$ with corresponding 3D instance masks and an open-vocabulary semantic feature for each instance.

\subsection{Overview}
\label{sec:method_overview}

Fig.~\ref{fig:pipeline} illustrates the overall pipeline of our method. Given a sequence of RGB and depth (RGB-D) frames with camera poses, we follow OnlineAnySeg~\cite{tang2025onlineanyseg} to maintain a global truncated signed distance function (TSDF)~\cite{curless1996volumetric} using voxel hashing~\cite{niessner2013hashing}. Then, we use CropFormer~\cite{qi2023cropformer} as the pretrained visual foundation model to generate 2D instance masks and construct the corresponding instance submaps. Each submap stores its associated voxels, semantic and geometric features, and historical observations to support online instance segmentation and scene updating.

For each incoming frame, we first back-project the 2D masks into 3D and extract their features. We then detect potential scene changes by comparing active submaps with the current RGB-D observation. Instead of immediately removing inconsistent instances, our multi-evidence RGB-D change verification module activates them for further verification, tracks their updates and merges, and evaluates subsequent observations against their latest states to confirm changes. Once confirmed, outdated instances and their exclusive voxels are removed from the global map. Meanwhile, new observations are continuously integrated, and instance submaps are periodically consolidated through our disjoint merging strategy. Finally, we extract the reconstructed scene and apply observation-based refinement (\emph{ObsRefine}) to improve the resulting 3D instance segmentation.

\subsection{Instance Representation and Association}
\label{sec:instance_association}

\paragraph{Instance submaps.}
To support both instance segmentation and scene updates, we record each instance's associated geometry and source observations. We represent instance $i$ at time $t$ by
\begin{equation}
\mathcal{Q}_i^t = \bigl(\mathcal{V}_i^t,\,\mathcal{O}_i^t,\,\mathbf{f}_i^t,\,\mathbf{g}_i^t,\,\mathcal{L}_i^t\bigr),
\label{eq:submap_state}
\end{equation}
where $\mathcal{V}_i^t$ is the set of global TSDF grid nodes associated with the instance, and $\mathcal{O}_i^t$ stores its source frames and corresponding 2D mask IDs. The semantic feature $\mathbf{f}_i^t \in \mathbb{R}^{d_s}$ and geometric feature $\mathbf{g}_i^t \in \mathbb{R}^{d_g}$ encode the instance's semantic information and local 3D shape, respectively, where $d_s$ and $d_g$ denote their feature dimensions. The identity history $\mathcal{L}_i^t$ records the representative instance ID and previously merged instance IDs to preserve associations through merging. Each submap stores references to the shared geometry, without maintaining a separate TSDF volume.

For each new 2D mask, we first find its corresponding 3D grid nodes. We save the source frame and mask ID, and extract semantic and geometric features~\cite{radford2021clip,choy2019fcgf} to create an initial instance. We then compare it with existing submaps. Spatial overlap, feature similarity, and support from other observations are used to find possible merge pairs.

\paragraph{Disjoint merging.}
To associate fragmented submaps, we adopt the visibility-aware overlap of OnlineAnySeg~\cite{tang2025onlineanyseg}:
\begin{equation}
o_{ij}^{t} =
\frac{|\mathcal{V}_i^t \cap \mathcal{V}_j^t|}
{|\operatorname{Vis}(\mathcal{V}_j^t,\mathcal{F}_i^t)|},
\label{eq:visible_overlap}
\end{equation}
where $\mathcal{F}_i^t$ contains the frames recorded in $\mathcal{O}_i^t$, and $\operatorname{Vis}$ returns the nodes visible in these frames. After rejecting pairs with insufficient visible support, we identify merge candidates using bidirectional overlap, semantic and geometric similarity, and third-view support.

OnlineAnySeg uses a global overlap matrix to find indirect relations between masks. However, one incorrect relation may connect several different objects and cause them to merge together. To prevent such incorrect chain merging within a single call, we rank candidate pairs by $p_{ij}^t$ and greedily select a set $\mathcal{M}_t$ satisfying
\begin{equation}
\begin{gathered}
p_{ij}^{t}=o_{ij}^{t}+o_{ji}^{t},
\qquad |\mathcal{M}_t|\leq k,\\[3pt]
\sum_{(u,v)\in\mathcal{M}_t}
\mathbf{1}\!\left[i\in\{u,v\}\right]
\leq 1,\qquad \forall i.
\end{gathered}
\label{eq:merge_priority}
\end{equation}
where $\mathbf{1}[\cdot]$ is the indicator function and $k=256$ limits the number of selected pairs per call. Thus, each instance participates in at most one selected pair. Features and overlap relations are updated after merging, and merged instances become eligible again in subsequent calls.

\subsection{RGB-D Change Verification}
\label{sec:change_verification}

An instance missing from the current image is not necessarily gone. It may be outside the camera view or hidden behind another object. Our change verification module therefore looks for observations that \emph{contradict} the mapped instance, rather than treating missing observations as changes.

We first render the existing map from the current camera viewpoint and compare it with the RGB-D frame in regions with reliable depth and instance assignments. Instances with sufficient depth or color contradictions are activated as change candidates for further verification. To reduce false detections caused by camera pose errors, we ignore frames with large discrepancies across the view.

\paragraph{Active submap tracking.}
Change verification may take several frames, during which an instance can receive new observations and merge with other instances. Its initial ID may therefore no longer identify the current instance. For each activated candidate, we retain its source frame and mask records and use them to track the associated current submap as merging proceeds. Each subsequent observation is evaluated against the latest surface geometry and colors of this submap. Once a change is confirmed, the associated current submap is passed to the instance retirement step.

\paragraph{RGB-D evidence.}
We project the tracked submap's surface points into the current RGB-D frame and compare their depths and colors with the corresponding observations. For each valid projected point $m$, we compute
\begin{equation}
\begin{aligned}
    \delta_m^D
    &= d_m^{\mathrm{meas}} - d_m^{\mathrm{proj}}, \\
    r_m^C
    &= \Delta_{\mathrm{Lab}}\!
    \left(\tilde{\mathbf{c}}_m^{\mathrm{obs}},
          \tilde{\mathbf{c}}_m^{\mathrm{map}}\right),
\end{aligned}
\label{eq:rgbd_residual}
\end{equation}
where $d_m^{\mathrm{meas}}$ and $d_m^{\mathrm{proj}}$ are the measured and projected depths, respectively. The color residual $\Delta_{\mathrm{Lab}}$ compares the observed and mapped colors in Lab space after smoothing and compensation for overall color shifts.

Depth evidence helps distinguish surface support, contradiction, and occlusion. Color evidence identifies large color differences at depth-consistent points, providing additional evidence for change even when the observed depth agrees with the mapped surface. We classify the two types of evidence as follows:
\begin{equation}
\begin{aligned}
    e_m^D
    &=
    \begin{cases}
        \text{support},
        & |\delta_m^D| \leq \epsilon_m, \\
        \text{contradiction},
        & \delta_m^D > \epsilon_m, \\
        \text{occlusion},
        & \delta_m^D < -\epsilon_m,
    \end{cases} \\[4pt]
    b_m^C
    &= \mathbf{1}\!\left[
        |\delta_m^D| \leq \epsilon_m
        \;\land\;
        r_m^C > \tau_C
    \right],
\end{aligned}
\label{eq:rgbd_evidence}
\end{equation}
where $\epsilon_m$ is the depth tolerance and $\tau_C$ is an adaptive color threshold. A larger measured depth indicates that the mapped surface may no longer be present, while a smaller depth indicates possible occlusion. The indicator $b_m^C$ provides additional contradiction evidence from color. Depth and color evidence can accumulate separately for the same instance across observations and are combined when confirming an instance change. Occluded points, invalid depths, and points outside the view are excluded from removal evidence.

\paragraph{Confirmation across observations.}
To reduce false detections caused by noise and partial occlusion, we accumulate evidence across observations. Only observations with sufficient reliable evidence are counted, and counted observations must be separated by a minimum time gap and viewpoint change. During verification, the tracked instance continues to update and merge, and each observation is evaluated against its latest surface.

For candidate $q$, let $\mathcal{S}_q^t$ denote its current surface points. Across counted observations, we accumulate the set $\mathcal{U}_q^t$ of points observed with valid, unoccluded depth and the set $\mathcal{C}_q^t$ of points contradicted by depth or color evidence. As the surface changes, we retain evidence only for points that remain on it. We define observation and contradiction coverage relative to the current surface as
\begin{equation}
\begin{aligned}
    \rho_q^{\mathrm{obs},t}
    &= \frac{|\mathcal{U}_q^t|}{|\mathcal{S}_q^t|}, \\
    \rho_q^{\mathrm{con},t}
    &= \frac{|\mathcal{C}_q^t|}{|\mathcal{S}_q^t|}.
\end{aligned}
\label{eq:verification_coverage}
\end{equation}
A change is confirmed when $\rho_q^{\mathrm{obs},t}\geq\tau_{\mathrm{obs}}$ and $\rho_q^{\mathrm{con},t}\geq\tau_{\mathrm{con}}$, with contradictions recorded in at least two counted observations. As an exception, the first counted observation after activation or a reset can also confirm a change if both coverage thresholds are met and depth and color contradictions each cover at least $\tau_{\mathrm{con}}$ of the current surface. Otherwise, evidence accumulation continues.

Conversely, if an observation matches a sufficiently large portion of the current surface in both depth and color, we reset the contradiction count and clear the accumulated evidence. After two such supporting observations, we deactivate the change candidate while retaining the instance for normal mapping.

\subsection{Instance Retirement and Map Update}
\label{sec:map_update}

Once a change is confirmed, we retire the current instance identified through its observation records. Removing the entire instance avoids leaving outdated parts that were not directly contradicted. Let $\mathcal{V}_{\mathrm{tar}}$ contain its TSDF nodes and $\mathcal{V}_{\mathrm{other}}$ the nodes used by other valid instances. We clear only exclusively owned nodes:
\begin{equation}
\mathcal{E}=\mathcal{V}_{\mathrm{tar}}\setminus\mathcal{V}_{\mathrm{other}}.
\label{eq:exclusive_nodes}
\end{equation}
We reset their TSDF values, fusion weights, and colors, retain shared nodes, and remove the retired instance from subsequent matching and queries. New observations are then fused into the updated map.

\subsection{Observation-Based Segmentation Refinement}
\label{sec:obsrefine}

At map export, we apply \emph{ObsRefine} to correct instance labels using 2D masks, depth maps, and camera poses saved during online mapping, without changing the geometry. For each instance $i$, we project nearby points into its associated frames. A frame supports an assignment if the point is depth-consistent and projects inside the mask, and opposes it if the point is reliably observable but fails these conditions. Occluded points and invalid depths are ignored. Let $s_i(p)$ and $r_i(p)$ count supporting and opposing frames, with at most one vote per frame and point.

Let $\mathcal{P}_i$ be the original instance mask and $\ell(p)=0$ indicate an originally unlabeled point. Among the evaluated points, we define addition and removal sets as
\begin{equation}
\begin{aligned}
\mathcal{A}_i &= \{p:\ell(p)=0,\ s_i(p)\geq 3,\ r_i(p)=0\},\\
\mathcal{D}_i &= \{p\in\mathcal{P}_i:r_i(p)\geq 3,\ s_i(p)=0\}.
\end{aligned}
\label{eq:obsrefine_votes}
\end{equation}
Each change therefore requires agreement from at least three frames and no contrary votes. We update the mask by
\begin{equation}
\mathcal{P}'_i =
(\mathcal{P}_i\setminus\mathcal{D}_i)
\cup
\left(\mathcal{A}_i\setminus\bigcup_{j\neq i}\mathcal{A}_j\right).
\label{eq:obsrefine_update}
\end{equation}
All sets are computed from the original labels, so points are not directly reassigned between instances. Unlabeled points claimed by multiple instances remain unlabeled. If $\mathcal{P}'_i$ is empty, we retain $\mathcal{P}_i$.
\section{Experiments}
\label{sec:experiments}

We evaluate our method on both static and long-term dynamic indoor scenes. For static
scene evaluation, we use ScanNet200 and SceneNN to assess the quality of online 3D
instance segmentation. For long-term dynamic scene evaluation, we use 3RScan and Flat to
examine the ability of our method to remove outdated instances and maintain an up-to-date
3D map. We first introduce the experimental setup, followed by quantitative results,
qualitative comparisons, and ablation studies.

\begin{figure}[!htbp]
    \centering
    \includegraphics[width=0.88\linewidth]{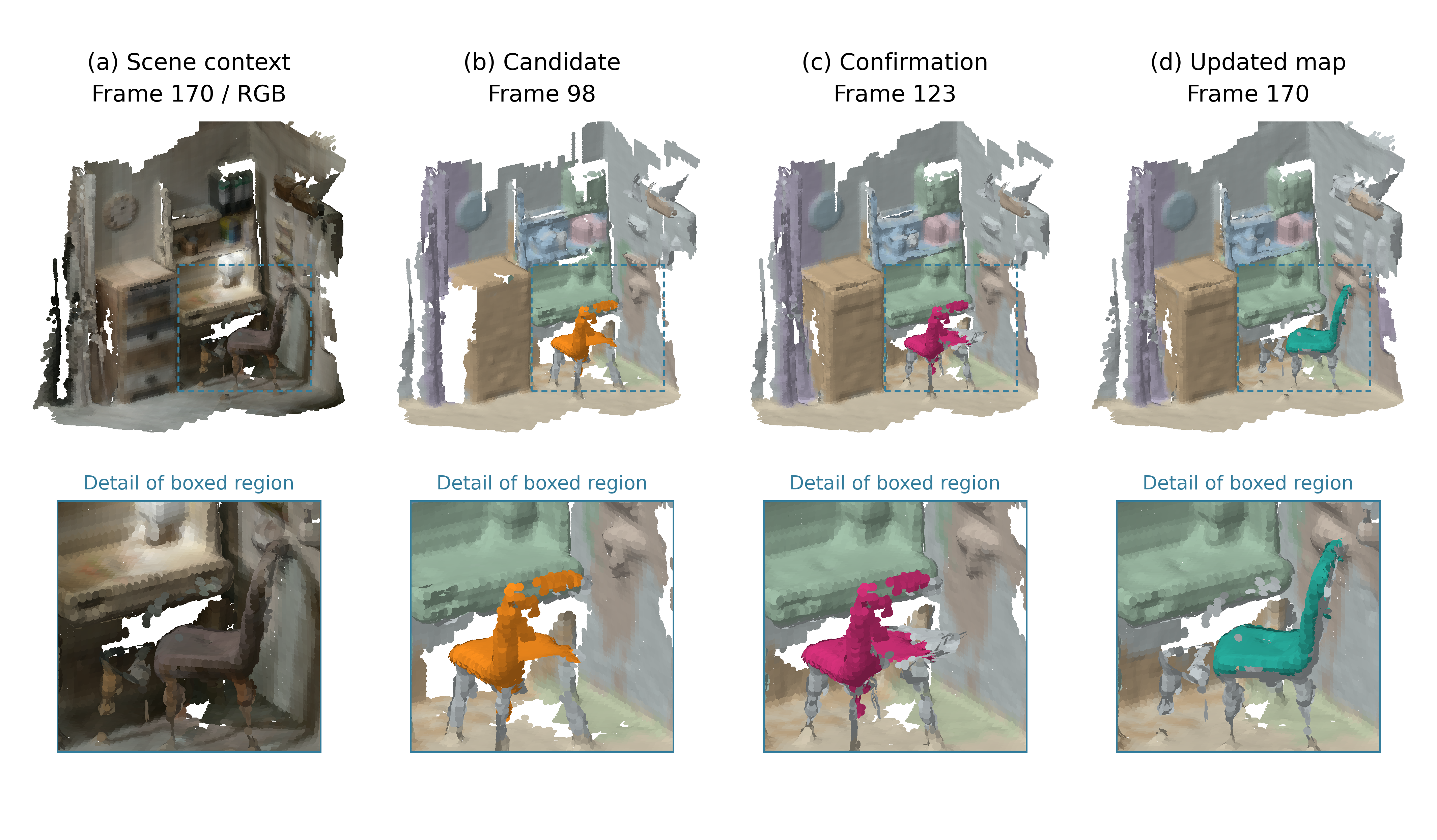}
    \caption{
        \textbf{Visualization of long-term scene updating.}
        (a) RGB scene context.
        (b) A change candidate is detected at frame 98.
        (c) The change is confirmed using subsequent
        observations at frame 123.
        (d) The updated scene map at frame 170.
        The enlarged regions illustrate the changes
        to the affected instance over time.
    }
    \label{fig:exp_qual_update}
\end{figure}

\subsection{Experimental Setup}
\label{sec:exp_setup}

\begin{table*}[t]
    \centering
    \footnotesize
    \setlength{\tabcolsep}{4pt}
    \renewcommand{\arraystretch}{1.12}

    \caption{
        \textbf{Full-sequence instance segmentation results
        on ScanNet200 and SceneNN.}
        For online methods, predictions are mapped from
        reconstructed geometry to ground-truth point clouds
        through point correspondences.
        Except for OnlineAnySeg and MaskClustering, baseline results are adopted from OnlineAnySeg~\cite{tang2025onlineanyseg}.
        \textsuperscript{$*\dagger$} and
        \textsuperscript{$*\ddagger$} denote the raw and
        ensembled outputs of SAM3D, respectively.
    }
    \label{tab:static}

    \begin{tabular}{@{}l|cc|ccc|ccc@{}}
        \toprule
        \multirow{2}{*}{\textbf{Method}}
        & \multirow{2}{*}{\textbf{Online}}
        & \multirow{2}{*}{\textbf{Zero-Shot}}
        & \multicolumn{3}{c|}{\textbf{ScanNet200}}
        & \multicolumn{3}{c}{\textbf{SceneNN}} \\

        & & &
        $\mathrm{AP}$ &
        $\mathrm{AP}_{50}$ &
        $\mathrm{AP}_{25}$ &
        $\mathrm{AP}$ &
        $\mathrm{AP}_{50}$ &
        $\mathrm{AP}_{25}$ \\
        \midrule

        EmbodiedSAM~\cite{xu2025embodiedsam}
        & \cmark & \xmark
        & \textbf{28.8} & \textbf{42.7} & 54.2
        & \textbf{20.1} & 32.5 & 46.3 \\

        OVIR-3D~\cite{lu2023ovir}
        & \xmark & \cmark
        & 14.4 & 27.5 & 38.8
        & 12.3 & 24.4 & 34.6 \\

        MaskClustering~\cite{yan2024maskclustering}
        & \xmark & \cmark
        & 19.7 & 36.4 & 51.4
        & 16.3 & 31.7 & 46.2 \\

        SAM3D~\cite{yang2023sam3d}\textsuperscript{$*\ddagger$}
        & \xmark & \cmark
        & 17.8 & 30.6 & 48.5
        & -- & -- & -- \\

        \midrule

        SAM3D~\cite{yang2023sam3d}\textsuperscript{$*\dagger$}
        & \cmark & \cmark
        & 9.6 & 24.8 & 49.6
        & 9.1 & 21.3 & 43.4 \\

        OnlineAnySeg~\cite{tang2025onlineanyseg}
        & \cmark & \cmark
        & 18.7 & 36.1 & 53.5
        & 17.8 & 35.3 & 59.7 \\

        Ours
        & \cmark & \cmark
        & 20.1 & 37.9 & \textbf{56.3}
        & 19.3 & \textbf{37.9} & \textbf{62.1} \\

        \bottomrule
    \end{tabular}
\end{table*}

\begin{table*}[!t]
    \centering
    \small
    \setlength{\tabcolsep}{3.0pt}
    \renewcommand{\arraystretch}{1.10}

    \caption{
        \textbf{Long-term scene evaluation on 3RScan and Flat.}
        All scores are percentages ($\uparrow$); bold marks the highest reported value.
        $P_{\mathrm{del}}$ and $R_{\mathrm{del}}$ denote deletion precision and recall.
    }
    \label{tab:exp_longterm}

    \begin{tabular}{@{}l|cccccc|cccccc@{}}
        \toprule
        \multirow{2}{*}{Method}
          & \multicolumn{6}{c|}{3RScan}
          & \multicolumn{6}{c}{Flat} \\
        & AP & $\mathrm{AP}_{50}$ & $\mathrm{AP}_{25}$ & $DQ$ & $P_{\mathrm{del}}$ & $R_{\mathrm{del}}$
        & AP & $\mathrm{AP}_{50}$ & $\mathrm{AP}_{25}$ & $DQ$ & $P_{\mathrm{del}}$ & $R_{\mathrm{del}}$ \\
        \midrule
        OnlineAnySeg & 6.58 & 14.91 & 33.35 & -- & -- & --
             & 34.49 & 45.08 & \textbf{57.65} & -- & -- & -- \\
        Panoptic Mapping & -- & -- & -- & 2.22 & 2.53 & \textbf{66.69}
             & -- & -- & -- & 13.74 & 13.77 & \textbf{98.14} \\
        Ours & \textbf{7.08} & \textbf{16.06} & \textbf{37.96} & \textbf{9.28} & \textbf{30.00} & 18.09
             & \textbf{36.05} & \textbf{46.25} & 52.63 & \textbf{75.67} & \textbf{98.18} & 76.75 \\
        \bottomrule
    \end{tabular}
\end{table*}

\noindent\textbf{Datasets.}
We use four RGB-D datasets. \textbf{ScanNet200}~\cite{rozenberszki2022language} extends ScanNet~\cite{dai2017scannet} with annotations for 200 semantic
categories. We evaluate all 312 scenes in its validation split. \textbf{SceneNN}~\cite{hua2016scenenn} contains
RGB-D sequences with annotated 3D scenes. Following OnlineAnySeg~\cite{tang2025onlineanyseg}, we use the same 12
selected scenes. These two datasets are used to evaluate instance segmentation in static
environments. \textbf{3RScan}~\cite{wald2019rio} provides multiple scans of indoor scenes with object
changes. We evaluate all 110 scan pairs, comprising an initial set of 50 pairs and 60
additional pairs. \textbf{Flat}, used in Panoptic Multi-TSDFs~\cite{schmid2022panoptic}, contains multiple RGB-D
observations of a single indoor environment. We use run1 and run2, which contain 400 and
362 input frames, respectively. Because Flat does not provide official 3D instance labels
for the final scan, we derive a 3D evaluation domain from its ground truth 2D instance
annotations and depth observations.

\begin{figure}[!htbp]
    \centering
    \includegraphics[width=0.92\linewidth]{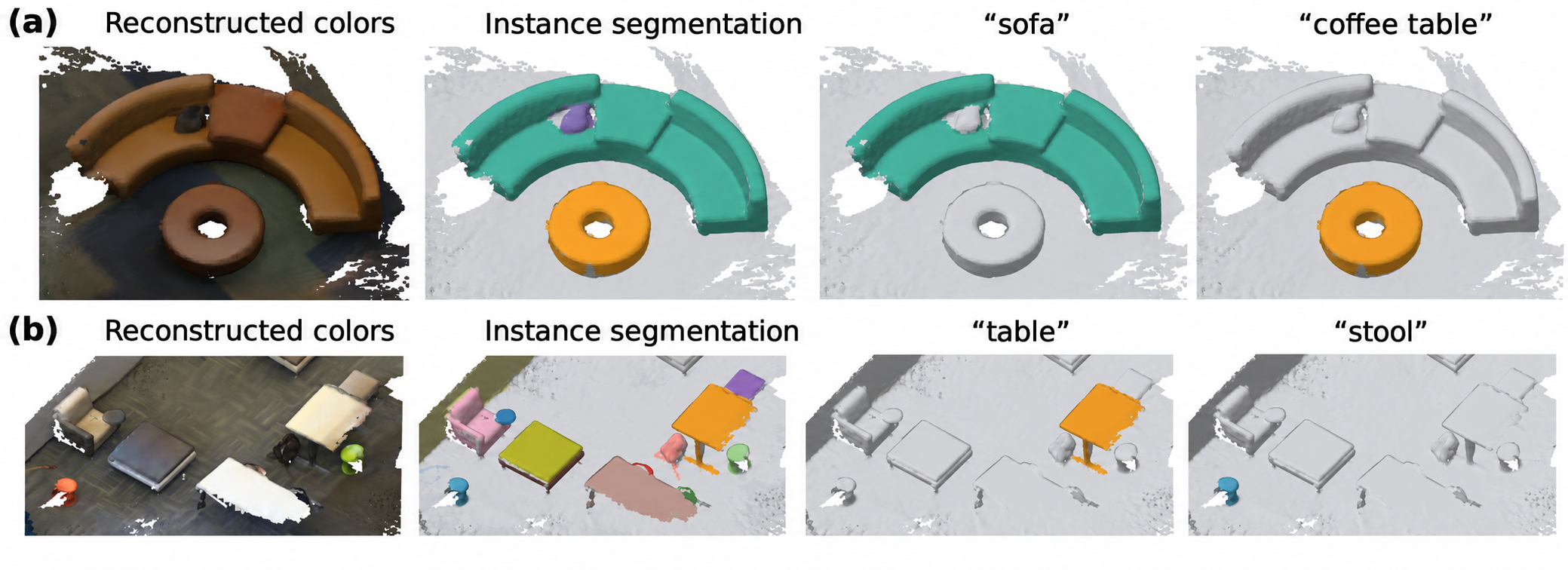}
    \caption{Open-vocabulary 3D instance retrieval with diverse text queries during online mapping.
    }
    \label{fig:exp_query}
\end{figure}

\noindent\textbf{Compared methods.}
For \textbf{static scenes}, we compare our method with three offline methods (OVIR-3D,
MaskClustering, and SAM3D-Offline) and three online methods (EmbodiedSAM, SAM3D-Online, and OnlineAnySeg) under consistent evaluation settings. For \textbf{long-term scenes},
we use OnlineAnySeg as the instance-segmentation baseline and Panoptic
Mapping~\cite{schmid2022panoptic} as a change-aware mapping baseline. Although OnlineAnySeg is not designed for long-term scene updating, we include it to benchmark instance segmentation performance in terms of average precision (AP). In contrast, Panoptic Mapping primarily targets change-aware reconstruction and is used to assess long-term scene updating capabilities rather than instance segmentation accuracy.

\noindent\textbf{Evaluation metrics.}
We evaluate instance segmentation and outdated-geometry removal separately.
For instance segmentation, we follow prior
work~\cite{tang2025onlineanyseg,yan2024maskclustering} and report
class-agnostic average precision at IoU thresholds of 0.25 and 0.50,
denoted as $\mathrm{AP}_{25}$ and $\mathrm{AP}_{50}$.
We additionally report AP averaged over nine
IoU thresholds from 0.50 to 0.90 in steps of 0.05.

To assess outdated-geometry removal, we report deletion quality ($DQ$),
deletion precision ($P_{\mathrm{del}}$), and deletion recall
($R_{\mathrm{del}}$).
Precision measures whether the method deletes the right instance points.
Recall measures whether the removal is complete.
$DQ$ summarizes both aspects by penalizing incorrect removals and
outdated geometry left behind:
\begin{equation}
    DQ = \frac{\mathrm{TP}}{\mathrm{TP}+\mathrm{FP}+\mathrm{FN}},
    \label{eq:exp_D}
\end{equation}
\begin{equation}
    P_{\mathrm{del}} = \frac{\mathrm{TP}}{\mathrm{TP}+\mathrm{FP}},
    \qquad
    R_{\mathrm{del}} = \frac{\mathrm{TP}}{\mathrm{TP}+\mathrm{FN}}.
    \label{eq:exp_PRdel}
\end{equation}
Here, TP counts outdated surface units correctly removed, FP counts incorrect removal predictions, and FN counts outdated surface units that remain unremoved, as determined by the evaluation protocol. Each surface unit is counted only once. Higher values indicate better performance for all metrics.

\noindent\textbf{Implementation and protocol.}
Our method maintains instance submaps within a shared global TSDF.
The static experiments use a global voxel size of 2.5\,cm.
For matched-input comparisons, the evaluated methods use the same
RGB-D frames, camera intrinsics, poses, and precomputed 2D instance masks.
Ground-truth instance and change annotations are used only for evaluation.
Our method is tested on NVIDIA RTX 4090. Full experiments are conducted on RTX PRO 6000 and A100 GPUs. Detailed configurations, session handling, and hardware information
are provided in the supplementary material.

\begin{figure*}[!t]
    \centering
    \includegraphics[width=0.76\textwidth]{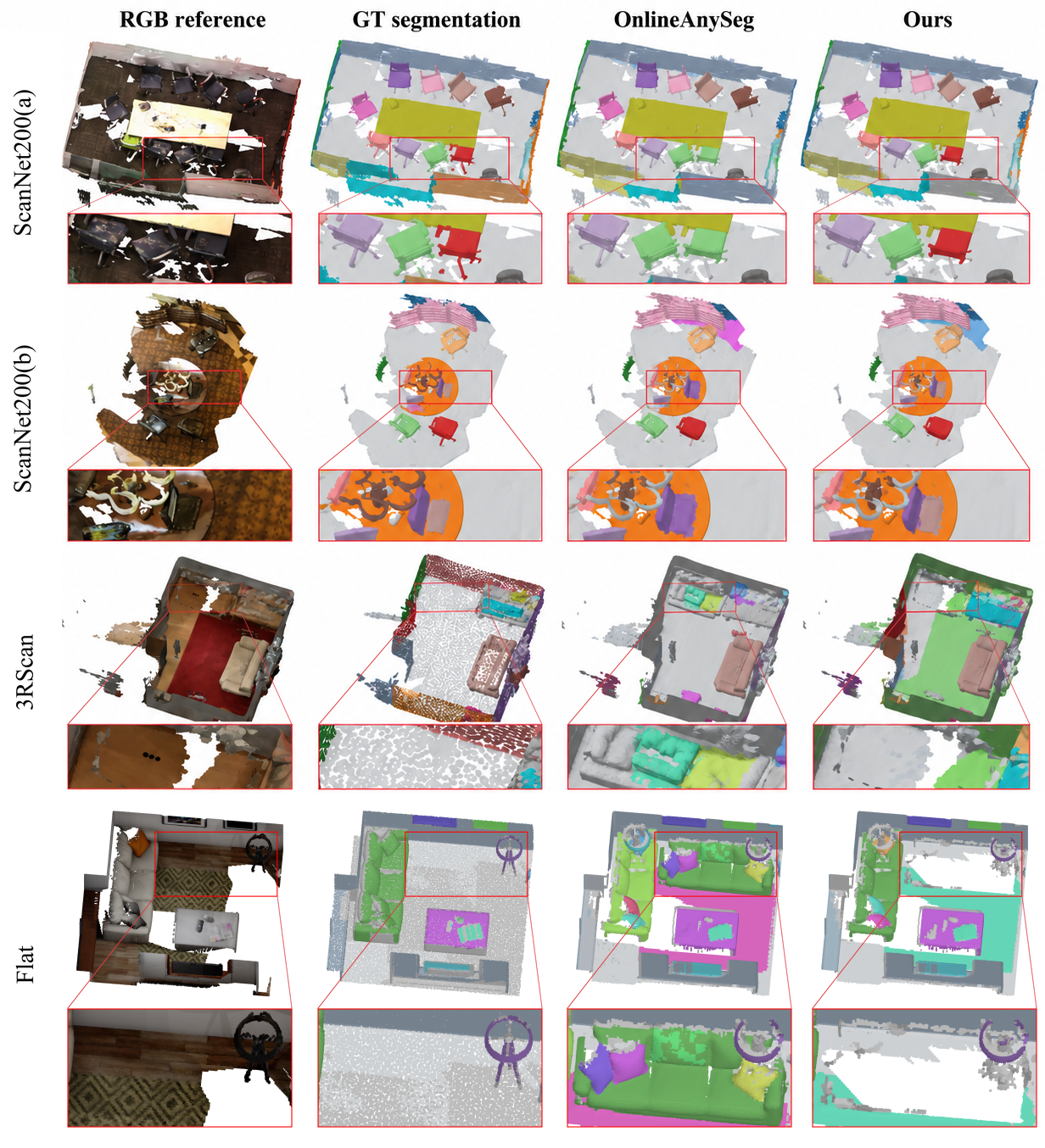}
    \caption{
        \textbf{Qualitative comparison of instance
        segmentation and long-term scene updating.}
        The first two rows show static scenes, and the
        last two rows show changing scenes.
        From left to right: RGB reference, ground-truth
        instance segmentation, OnlineAnySeg, and ours.
        The enlarged regions highlight differences in
        instance segmentation and the removal of
        outdated geometry.
    }
    \label{fig:exp_qual_comparison}
\end{figure*}

\subsection{Quantitative Results}
\label{sec:exp_quant}

\noindent\textbf{Results on static scenes.}
Tab.~\ref{tab:static} compares the final instance segmentation results on ScanNet200 and SceneNN. Compared with OnlineAnySeg, our method achieves relative AP improvements of 7.49\% on ScanNet200 and 8.43\% on SceneNN. We also observe consistent improvements in both $\mathrm{AP}_{50}$ and  $\mathrm{AP}_{25}$ across the two datasets. These results demonstrate that the proposed instance representation and export-time refinement improve instance segmentation quality in static scenes.

\noindent\textbf{Results on long-term scenes.}
Using identical inputs and OnlineAnySeg’s default settings, our method achieves relative AP improvements of 7.60\% on 3RScan and 4.52\% on Flat over OnlineAnySeg (Tab.~\ref{tab:exp_longterm}). These results show that our method improves instance segmentation in changing scenes. However, AP alone does not fully reflect whether outdated instances and geometry have been removed. We therefore further evaluate scene updating using deletion metrics.

For long-term correction, we compare our method with Panoptic Mapping, which supports staged and continuous updating. We adopt its better-performing staged strategy under our evaluation protocol (see supplementary material), although it requires the change time to be specified in advance. In contrast, our method automatically detects and verifies changes throughout the sequence, offering a practical advantage for continuous long-term observation. Under identical inputs, our method achieves higher deletion precision and DQ on both datasets, albeit with lower recall. These results reflect the conservative deletion strategy guided by our RGB-D Change Verification module. Compared with Panoptic Mapping, our method is less prone to incorrectly deleting other objects in the scene. 

Our change verification operates on instance-level submaps. Therefore, the final deletion quality is inherently affected by the quality of the underlying online instance segmentation. This dependency is particularly pronounced on 3RScan, where low-resolution depth makes 3D instance segmentation challenging, potentially producing fragmented or over-merged instances that lead to incomplete or incorrect instance-level retirement. We provide a detailed analysis of the relationship between instance quality and deletion performance in the supplementary material, showing that instances with more reliable spatial support consistently achieve better deletion quality.

\noindent\textbf{Computational cost.}
Compared with OnlineAnySeg, our method increases runtime by 76.53\% while reducing peak PyTorch memory allocation by 70.60\%. Measurement details are provided in the supplementary material.

\subsection{Qualitative Results}
\label{sec:exp_qual}
Fig.~\ref{fig:exp_qual_update} illustrates the progression of long-term scene updating, from detecting potential changes to verifying and removing outdated instances. Once a change candidate is activated, subsequent observations are used to verify the change while tracking the instance across updates and merges. Upon confirmation, the outdated instance and its exclusively associated geometry are removed. Fig.~\ref{fig:exp_query} demonstrates open-vocabulary instance retrieval, where natural language queries are matched with the aggregated semantic features of reconstructed instances without predefined categories. Finally, Fig.~\ref{fig:exp_qual_comparison} compares our method with OnlineAnySeg on static and long-term scenes. Our method better separates incorrectly merged objects in static scenes and removes outdated geometry in changing scenes, producing more consistent instance segmentation and scene reconstruction.

\subsection{Ablation Study}
\label{sec:exp_ablation}

We conduct ablation studies on 3RScan and Flat using instance segmentation quality (AP) and deletion quality (DQ). Further results are provided in the supplementary material.

\begin{table}[t]
    \centering
    \footnotesize
    \setlength{\tabcolsep}{3pt}
    \renewcommand{\arraystretch}{1.12}

    \caption{
        \textbf{Ablation study on 3RScan and Flat.}
        All values are percentages.
        Bold indicates the highest value for each metric
        within each dataset.
    }
    \label{tab:exp_ablation}

    \resizebox{0.92\columnwidth}{!}{%
        \begin{tabular}{@{}l|cc|cc@{}}
            \toprule
            \multirow{2}{*}{\textbf{Method}}
                & \multicolumn{2}{c|}{\textbf{3RScan}}
                & \multicolumn{2}{c}{\textbf{Flat}} \\
                & AP & $DQ$
                & AP & $DQ$ \\
            \midrule

            Full Method
                & 7.08 & 9.28
                & \textbf{36.05} & \textbf{75.67} \\

            w/o Change Correction
                & \textbf{7.29} & --
                & 33.99 & -- \\

            w/o Disjoint Merge
                & 6.56 & \textbf{9.56}
                & 35.77 & 70.29 \\

            w/o ObsRefine
                & 6.78 & 9.28
                & 33.93 & 75.66 \\

            w/o Full Instance Retirement
                & 7.18 & 5.81
                & 34.30 & 18.04 \\

            w/o Multi-Frame Confirmation
                & 6.23 & 7.45
                & 30.35 & 69.62\\

            \bottomrule
        \end{tabular}%
    }
\end{table}

Tab.~\ref{tab:exp_ablation} analyzes the contribution of each component to segmentation quality and long-term correction. Change Correction provides the mechanism for removing outdated scene content. Since AP does not explicitly reward correct deletion, enabling Change Correction may reduce AP when valid regions are removed, as observed on 3RScan. Removing Disjoint Merge or ObsRefine reduces AP on both datasets, showing their importance for instance segmentation. On 3RScan, Disjoint Merge improves AP at the cost of a slight decrease in DQ, reflecting a trade-off between segmentation quality and deletion quality.

Removing Full Instance Retirement reduces DQ, especially on Flat, highlighting the importance of retiring entire outdated instances. Removing multi-frame confirmation lowers AP and DQ on both datasets. On 3RScan, it causes the largest AP drop across ablations (7.08\% to 6.23\%). This supports the importance of repeated observations for change confirmation and preserving segmentation quality.
\section{Conclusion}
\label{sec:conclusion}

We present an online framework for zero-shot 3D instance segmentation and long-term scene updating. Instance submaps and disjoint merging support online association, while RGB-D verification identifies outdated instances for retirement and removal of exclusively owned geometry. ObsRefine further improves 3D instance labels at export. Experiments on ScanNet200, SceneNN, 3RScan, and Flat demonstrate improved instance segmentation and effective long-term map updating.

\paragraph{Limitations.}
\label{sec:limitations}
Our method depends on online instance segmentation quality. Fragmented instances may leave outdated geometry, while over-merged instances may cause valid geometry to be removed. Future work will improve computational efficiency and robustness to noisy input frames, particularly when depth
measurements are unreliable or 2D instance masks are inaccurate.

\clearpage
{
    \small
    \bibliographystyle{ieeenat_fullname}
    \bibliography{main}
}

\end{document}